\documentclass[10pt,twocolumn,letterpaper]{article}
\PassOptionsToPackage{table}{xcolor}
\usepackage[pagenumbers]{cvpr}   %

\usepackage{fix-cm} %
\usepackage{tabularx}
\usepackage{microtype}
\usepackage{placeins}
\usepackage{tikz}
\usetikzlibrary{arrows.meta,positioning,fit,backgrounds}
\definecolor{BestCell}{HTML}{D6EEDC}
\definecolor{SecondCell}{HTML}{FFF1C7}

\definecolor{cvprblue}{rgb}{0.21,0.49,0.74}
\usepackage[pagebackref,breaklinks,colorlinks,allcolors=cvprblue]{hyperref}
\hypersetup{pdftitle={Probing Pretrained Image Generators for Universal Vision Tasks},
  pdfauthor={Tiange Xiang, Kristine Lu, Ehsan Adeli, Li Fei-Fei}}
\def\confName{CVPR}
\def\confYear{2027}
\title{Probing Pretrained Image Generators for Universal Vision Tasks}
\author{%
Tiange Xiang$^{1,2*}$ \qquad Kristine Lu$^{2}$ \qquad Ehsan Adeli$^{1}$ \qquad Li Fei-Fei$^{1}$\\[2pt]
$^{1}$Stanford \qquad $^{2}$MIT\\[1pt]
{\small $^{*}$Part of work done when visiting Kaiming He at MIT.}\\[1pt]
\href{https://tiangexiang.github.io/vgi/}{vgi.stanford.edu}%
}
\makeatletter
\patchcmd{\@maketitle}{\vskip .375in}{\vskip .11in}{}{}
\patchcmd{\@maketitle}{\vspace*{24pt}}{\vspace*{6.9pt}}{}{}
\patchcmd{\@maketitle}{\vspace*{12pt}}{\vspace*{2pt}}{}{}
\makeatother
\begin{document}
\raggedbottom
\setcounter{topnumber}{1}
\setcounter{dbltopnumber}{1}
\maketitle
\begin{abstract}
Modern image generators are trained to follow text instructions, yet text alone struggles on vision tasks that demand exact pixel layouts and output formats.
We hypothesize that such large-scale pretraining already gives these models broad visual knowledge, and that all we need is a better method to bring it out.
In this research, we find that a good probing method can be as simple as modulating layer feature outputs while keeping all pretrained weights frozen. With guidance from even a single visual demonstration pair at test time, pretrained generators can be steered toward the desired output distribution.
We create Generalist Vision Bench, collecting thirteen established vision tasks scored from 0\% (copying the input) to 100\% (ground truth). Our experiments show that with only 16 randomly chosen demonstration pairs, the average performance of six pretrained generators rises from 20\% to 55\% on validation and from 23\% to 57\% on test (17,511 queries).
This simple probe also reveals interesting properties, including shared task structure and the ability to predict heavy fine-tuning rankings. Its potential is further validated on additional official vision benchmarks and more challenging tasks within and beyond vision tasks.
\end{abstract}

\suppressfloats[t] %
\begin{figure}[t]
\centering
\includegraphics[width=\linewidth]{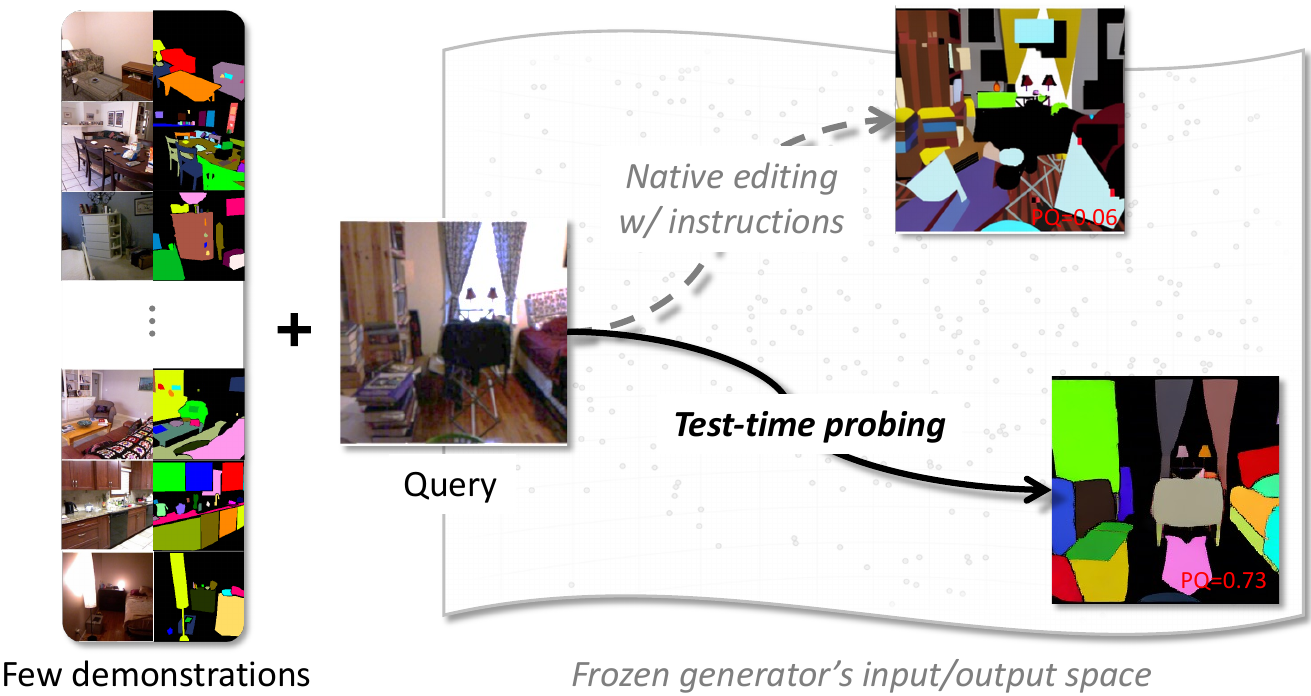}
\vspace{-2em}
\caption{\textbf{Probing a frozen image generator with paired visual demonstrations to approach universal vision tasks.}
In this example, with language instructions alone, native editing misinterprets the instance-segmentation task. We hypothesize that the pretrained generator is already capable of such a task, and a simple probe at test time steers the model toward a more accurate output distribution while keeping model weights unmodified.}
\label{fig:teaser}
\vspace{-1em}
\end{figure}

\section{Introduction}
\label{sec:intro}
Modern image generators and editors have shown strong performance in
visual content creation~\cite{fluxklein,qwenimage,emuedit,varedit2026}. Their success
builds on large-scale training on images paired with natural-language instructions. However, conveying intent through language becomes harder when the required
output is precise. Classic computer vision tasks, such as instance
segmentation, require specific output formats and spatially
accurate predictions~\cite{painter,visualcloze}. Short text prompts carry too little detail for exact pixel layouts, colors, and boundaries, which can hide a generator's full capability when it is prompted to accomplish specific vision tasks. The optimal instruction can instead be a representation that is not human-readable.
This motivates supplementing language instructions with visual demonstrations~\cite{visualprompting,promptdiffusion,visii,visualcloze}.

We hypothesize that large-scale generative training
provides broad visual knowledge to image generators, including the ability to
produce outputs for universal vision tasks - any established or example-defined task that has clear rules for pairing inputs and outputs. We therefore attribute the failure of pretrained generators on these tasks to the ambiguity of natural-language instructions. Additional paired visual demonstrations supplement them with a more precise definition of the task.
In our experiments, we find that even a single demonstration pair can steer the frozen generator much closer toward the desired task at test time. In this work, we present a simple method that uses the provided demonstrations as guidance to fit lightweight per-channel modulation parameters, reshaping the generator's existing features to elicit its task capabilities (Fig. \ref{fig:teaser} illustrates this idea). We evaluate it on thirteen dense and sparse vision tasks with six pretrained generators across diffusion and autoregressive families, as well as on official vision benchmarks and more challenging tasks within and beyond vision.

We make three contributions. \emph{(1)~A simple probe for universal vision tasks:} we show that learning tiny per-channel adjustments on block-wise features from a few visual demonstrations, with all pretrained weights frozen, elicits specific vision-task outputs surprisingly well (\cref{sec:method}). \emph{(2)~Generalist Vision Bench and extended evaluations:} we build a comprehensive benchmark of thirteen vision tasks from established public datasets spanning appearance, semantics, geometry, and keypoints to compare frozen image generators with baseline generalist models; additional tests on more challenging tasks validate our claims further (\cref{sec:benchmark,sec:extended-tasks}). \emph{(3)~Strong empirical evidence and analysis:} with 16 examples, our probe raises the average normalized score of six frozen generators from 20\% to 55\% (where 0\% copies the input and 100\% matches ground truth) and delivers partial gains on harder tasks, with gains that depend strongly on pretrained weights (\cref{sec:method,sec:ablations,sec:extended-tasks}). The learnt probes also allow us to interpret internal properties of pretrained generators that are valuable to the broader research community (\cref{sec:model-analysis}).

\emph{Unlike most prior work that trains or fine-tunes a new generalist vision model on a curated list of vision tasks, we argue that such task-specific training is not necessary. Our evidence shows that \textbf{large-scale pretrained image generators already act as latent multi-task foundations}. Visual examples supplement the limits of text prompts, and a minimal frozen-weight probe unlocks, and enables us to study, their vision capabilities without any specialized designs.}

\section{Related Work}
\label{sec:related}

\noindent\textbf{Generative models as vision solvers.}
Instruction-guided editors such as InstructPix2Pix~\cite{instructpix2pix},
FLUX.1~\cite{fluxkontext}, BAGEL~\cite{bagel}, and
VAREdit~\cite{varedit2026} are trained to follow language, not to produce task
outputs, yet prior work suggests they encode much of the needed knowledge. Intrinsic
LoRA~\cite{intrinsiclora} uses a small LoRA to recover depth, normals, and albedo
from image generators, and a study of open
editors~\cite{zeroshoteditors} finds non-trivial depth, normals, and
segmentation from prompts alone, although following the required output format
remains a bottleneck. Many methods instead add task supervision through
training: Marigold~\cite{marigold}, Lotus~\cite{lotus},
InstructDiffusion~\cite{instructdiffusion}, Vision Banana~\cite{visionbanana},
DICEPTION~\cite{diception}, Edit2Perceive~\cite{edit2perceive}, and the
concurrent Open Vision Banana~\cite{openvisionbanana} fine-tune generators on task data,
ReChannel~\cite{rechannel} adds a task LoRA and readout head, and
ReVision~\cite{revision} trains a parameter generator offline. Composition and
spatial reasoning rely on merging separately trained models, as in Composable
Diffusion~\cite{composablediff} and task arithmetic~\cite{taskarithmetic}, or on
fine-tuning editors on thousands of puzzles, as in AMAZE~\cite{amaze}. We ask instead how much task capability frozen generators hold: a few demonstrations fit a lightweight probe, with no new task head, parameter generator, or in-context learner.

\noindent\textbf{Visual model steering.}
Visual
prompting~\cite{visualprompting}, IMProv~\cite{improv}, Painter~\cite{painter}, SegGPT~\cite{seggpt},
PromptDiffusion~\cite{promptdiffusion}, VisualCloze~\cite{visualcloze},
RelationAdapter~\cite{relationadapter}, and CrossPair~\cite{crosspair} train
models to read demonstrations from context, while Analogist~\cite{analogist} does so without
training; VTM~\cite{vtm} and Chameleon~\cite{chameleon} meta-train few-shot dense predictors that adapt a small set of task-specific parameters. All keep the demonstrations in the
context of every query; we use them only as fitting supervision and drop them at prediction. VDC~\cite{vdc2026} instead derives an editing condition from one paired example without fine-tuning.
Other methods optimize the conditioning itself. Prompt
tuning~\cite{prompttuning}, prefix tuning~\cite{prefixtuning}, Textual
Inversion~\cite{textualinversion}, and instruction inversion from before--after
pairs, as in VISII~\cite{visii}, learn inputs to frozen models; TokenVerse~\cite{tokenverse} extends conditioning to
modulation spaces.
Closer in form, FiLM~\cite{film} modulates intermediate features, and
BitFit~\cite{bitfit}, SSF~\cite{ssf}, (IA)$^3$~\cite{ia3}, and
DiffFit~\cite{difffit} adapt frozen networks through per-channel biases and
scales; ReFT~\cite{reft} and visual task vectors~\cite{visualtaskvectors} steer
hidden representations. These methods target classifiers, language models, class-conditional generators, or
visual prompting models. We learn tiny per-channel adjustments (shifts, scales, and gates) on a generator's built-in feature-control signals at test time, eliciting image-to-image tasks from instruction-following generators. The probe is deliberately minimal, and we show evidence that such a simple method is effective across generators and tasks.

\noindent\textbf{Adaptation from few examples at test time.}
Test-time training~\cite{sunttt} learns during evaluation, from
self-supervision or, more recently, from task demonstrations in language
models~\cite{tttfewshot}, visual ARC solvers~\cite{varc}, and visual in-context
learners~\cite{vict}; Tent~\cite{tent} and TPT~\cite{tpt} update only
normalization scales and shifts or prompts of trained models, but without
labels. For generators, In-Context LoRA~\cite{incontextlora} and
Gen2Gen~\cite{gen2gen}
adapt weights to new visual mappings, Delta-Adapter~\cite{deltaadapter} relies on
an offline-trained adapter, and Edit2Restore~\cite{edit2restore} fits LoRA on FLUX.1
for restoration tasks. Our method
learns a shared per-channel probe from a few demonstrations with the generator's own training loss, needing no pretrained adapter or weight
update such as LoRA~\cite{lora}. Methods that update weights make it hard to separate learning a new skill from reading out pretrained knowledge. Probing studies separate what a representation encodes from what the probe itself learns through control tasks~\cite{controltasks} or description length~\cite{mdlprobing}; we instead keep the probe minimal with the base weights untouched, and test how much its gains depend on pretraining. In language models, demonstrations often serve to recognize a task the model already holds~\cite{taskrecognition}, and our controls ask how far this view, rather than task learning, holds for generators.

\section{Methods}
\label{sec:method}

\subsection{Preliminaries}
\noindent\textbf{The interface.} As studied in~\cite{painter,visualcloze}, ordinary image pixels with RGB channels are good media to represent most vision tasks' inputs and outputs---for example, depth as grayscale brightness and keypoints as colored dots, with simple pre- and postprocessing to convert to and from standard task formats; designing these processors is not the focus of this research. We instead ask whether generalist models already exist under this commonly adopted interface.

\noindent\textbf{The solver.} The focus of this work is to study whether generative models originally trained to generate images by following language instructions can serve as universal vision task solvers. Specifically, we consider generators broadly, including both diffusion and AR models that take an input image and an instruction, with or without separate tokenizers.
General-purpose text-to-image generators and editors were trained on internet-scale images, therefore some well-defined tasks may have been explicitly included in training with paired language instructions, such as ``detect the salient objects in the image'' (\cref{sec:results}). As a result, the strongest pretrained generators perform well zero-shot on those tasks. Vision Banana~\cite{visionbanana} is a good example that shows instruction tuning on an enumerated set of tasks enables better zero-shot performances. However, pretrained generators still show limited generalization abilities on uncommon tasks or tasks that are hard to specify clearly in language.

\subsection{Proof of Concept}
\label{sec:poc}
\begin{table}[t]
\centering
\caption{\textbf{Proof-of-concept experiments.}
Native editing ($\delta_1$ 0.50, mIoU 0.44) and task-specific LoRA fine-tuning (0.89, 0.63) define 0\% and 100\% of the gap closed. All variants are fitted to the LoRA reference's features and outputs.
Features shows illustrative t-SNE plots of features from a middle layer in the model,
with the LoRA reference in \textcolor[HTML]{0072B2}{blue} and each experiment in \textcolor[HTML]{D55E00}{orange}.
Params. counts added trainable parameters; base weights stay unmodified.}
\label{tab:poc}
\vspace{-0.5em}
{\scriptsize
\setlength{\tabcolsep}{0.5pt}
\renewcommand{\arraystretch}{1.12}
\newcommand{\poctsne}[1]{\raisebox{-.45\height}{%
  \includegraphics[width=.42in,height=.168in,keepaspectratio]{#1}}}
\begin{tabular*}{\columnwidth}{@{\extracolsep{\fill}}l
  *{2}{>{\centering\arraybackslash}p{.36in}>{\centering\arraybackslash}p{.42in}}r@{}}
\toprule
& \multicolumn{2}{c}{\makebox[0pt][c]{\textbf{Depth estimation}}}
& \multicolumn{2}{c}{\makebox[0pt][c]{\textbf{Semantic segmentation}}} & \\
\cmidrule(lr){2-3}\cmidrule(lr){4-5}
\textbf{Experiments}
& \makebox[0pt][c]{Gap closed $\uparrow$}
& Features
& \makebox[0pt][c]{Gap closed $\uparrow$}
& Features
& Params.\\
\midrule
\texttt{(A):} Image feature shifts
& 90.2\% & \poctsne{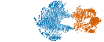} & 69.5\% & \poctsne{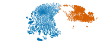} & 0.06M\\[3pt]
\texttt{(B):} \texttt{(A)} + image scales
& 92.9\% & \poctsne{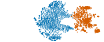} & 76.7\% & \poctsne{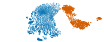} & 0.12M\\[3pt]
\texttt{(C):} \texttt{(B)} + image gates
& 99.2\% & \poctsne{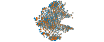} & 92.7\% & \poctsne{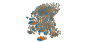} & 0.18M\\[3pt]
\texttt{(D):} MLP adapters
& 98.7\% & \poctsne{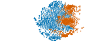} & 95.9\% & \poctsne{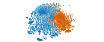} & 7.87M\\[3pt]
\bottomrule
\end{tabular*}}
\vspace{-1em}
\end{table}

\begin{figure}[t]
\centering
\includegraphics[width=\columnwidth]{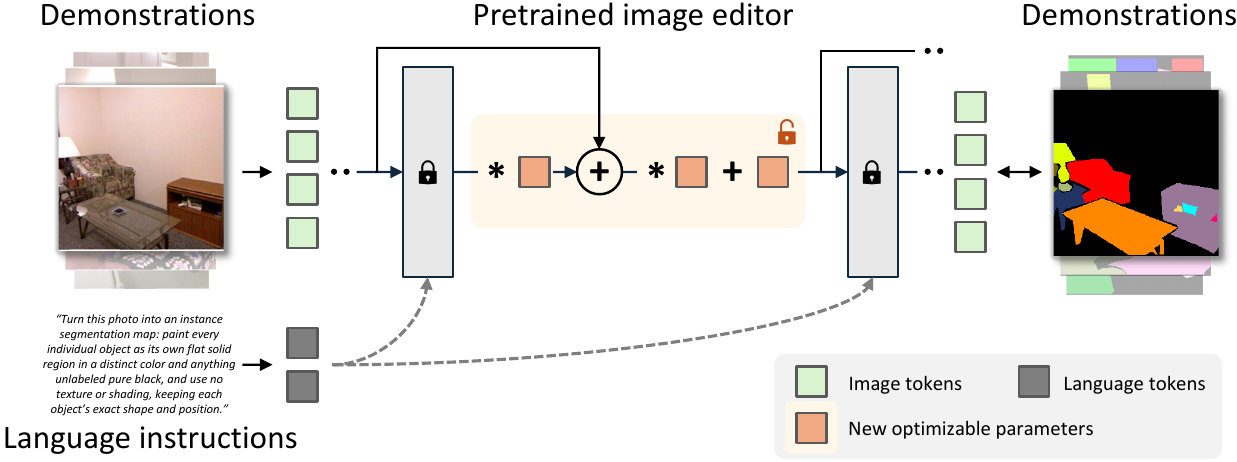}
\vspace{-2em}
\caption{\textbf{Method overview.} Paired demonstrations supervise a lightweight per-channel modulation-like probe across layers of a pretrained image generator; only the probe is fitted at test time.}
\label{fig:method}
\vspace{-1em}
\end{figure}

To study whether a pretrained image generator is capable of solving universal vision tasks, we first ask three questions: is there a better task specification than natural language; which minimal parameters can express that performance; and do those parameters rely on pretraining?
We start with a quick hypothesis test using FLUX.2 4B~\cite{fluxklein} on two common vision tasks: depth estimation on Hypersim~\cite{hypersim} and semantic segmentation on COCO~\cite{coco}, with offline training.

\noindent\textbf{The limits of pretrained generators.} Native editing with a language instruction gives a baseline reference, and task-specific model fine-tuning with high-rank LoRA~\cite{lora} gives the weight-tuned upper bound. LoRA tuning raises depth $\delta_1$ (fraction of pixels within $1.25\times$ of true depth) from 0.50 to 0.89 and segmentation region overlap (mIoU) from 0.44 to 0.63. If this gap stems from the limited information in the instruction rather than from missing knowledge, a better instruction should close much of it. We therefore freeze all weights and optimize only the continuous prompt vectors (0.25M context-token values from FLUX.2's text encoder) with the task loss on the same data. This closes 98.2\% of the gap for depth and 58.9\% for segmentation. This partially supports our claim about the ambiguity of natural language, as a continuous instruction without a natural reading elicits much of the tuned performance. But even a highly optimized instruction still leaves much of the segmentation gap open.

\noindent\textbf{The gap to the weight-tuned upper bound.} To close the remaining gap without modifying pretrained model weights, we act on the generator's internal feature representations (image tokens only) between consecutive layers. We compare four simple variants: \texttt{(A)}: channel-wise shifts; \texttt{(B)}: \texttt{(A)} + channel-wise scales; \texttt{(C)}: \texttt{(B)} + channel-wise gates; and \texttt{(D)}: a small two-layer network (MLP adapter) that can mix across channels. To test expressivity alone, each variant starts from an empty prompt and fits only its additional parameters to match the LoRA fine-tuned features with a denoising objective. Scales and gates improve both tasks (Table~\ref{tab:poc}): \texttt{(C)} closes 99.2\% and 92.7\% of the depth and segmentation gaps with far fewer parameters than \texttt{(D)}. On the benchmark in \cref{sec:experiments}, a similar modulation adjustment for layer features surpasses optimizing prompt tokens alone on every vision task ($59.2\%$ vs.\ $47.9\%$ on average). \emph{Per-channel feature adjustments thus reshape features toward the reference distribution and express most of its gain} with fewer than $1/2000$ of the upper bound's LoRA parameters.

\noindent\textbf{Probing pretrained knowledge.} Weight tuning with LoRA changes the underlying learned patterns, so it can build new features beyond pretrained ones, whereas adjustments applied on features defer the propagation to the original pretrained layers. If they mainly rely on pretraining, they should underperform weight tuning once the weights are not trained at all. We therefore fit LoRA and \texttt{(C)} with the task loss on \emph{randomized weights}, redrawing from a Gaussian matching its statistics. Weight tuning with LoRA still closes 60.7\% and 45.1\% of the depth and segmentation gaps, whereas \texttt{(C)} closes only $32.9\%$ on depth and falls below native editing on segmentation ($-91.1$\%). \emph{Under the same supervision, these compact feature adjustments thus proved to depend on pretrained weights far more than weight tuning methods.}

\subsection{Probing at Test Time}\label{sec:probing}
\definecolor{row_color}{HTML}{F3F8FC}

\begin{table}[t]
\centering
\caption{\textbf{Generalist Vision Bench} collects thirteen tasks in four families from well-established public datasets.}
\vspace{-0.5em}
\label{tab:datasets}
{\fontsize{7.5}{8.8}\selectfont
\setlength{\tabcolsep}{2pt}
\renewcommand{\arraystretch}{1.12}
\begin{tabularx}{\columnwidth}{@{}l >{\raggedright\arraybackslash}X@{}}
\toprule
\textbf{Task} & \textbf{Datasets}\\
\midrule
\rowcolor{row_color}
\multicolumn{2}{@{}l}{\emph{Appearance Restoration}}\\
Colorization & DIV2K~\cite{div2k}, ADE20K~\cite{ade20k}\\
Inpainting & DIV2K~\cite{div2k}, Urban100~\cite{urban100}\\
Deblurring & GoPro~\cite{gopro}, RealBlur-J~\cite{realblur}\\
Denoising & SIDD~\cite{sidd}, CBSD68~\cite{cbsd68}\\
Super-resolution & DIV2K~\cite{div2k}, Urban100~\cite{urban100}\\
\midrule
\rowcolor{row_color}
\multicolumn{2}{@{}l}{\emph{Semantic Prediction}}\\
Edge detection & BSDS500~\cite{bsds500}, NYUDv2-HED~\cite{nyuv2,hed}\\
Saliency & DUT-OMRON~\cite{dutomron}, ECSSD~\cite{ecssd}, PASCAL-S~\cite{pascals}\\
Semantic seg. & ADE20K~\cite{ade20k}, NYUv2-40~\cite{nyuv2,nyu40}, CamVid~\cite{camvid,segnet}\\
Instance seg. & NYUv2~\cite{nyuv2}, VOC2012~\cite{voc}\\
\midrule
\rowcolor{row_color}
\multicolumn{2}{@{}l}{\emph{Geometry Prediction}}\\
Relative depth & NYUv2~\cite{nyuv2}, DIODE~\cite{diode}\\
Surface normals & DIODE~\cite{diode}, NYUv2-GeoNet~\cite{nyuv2,geonet}\\
\midrule
\rowcolor{row_color}
\multicolumn{2}{@{}l}{\emph{Keypoint Localization}}\\
Human pose & MPII~\cite{mpii}, FLIC~\cite{flic}, LSP~\cite{lsp}\\
Face landmarks & 300-W~\cite{faces300w}, COFW-68~\cite{cofw,cofw68}\\
\bottomrule
\end{tabularx}}
\vspace{-1em}
\end{table}

\begin{table}[t]
\centering
\caption{\textbf{Image generators used here.} They differ in size, architecture (diffusion vs.\ autoregressive, AR), modulation, and generation space (latent vs.\ raw pixels); a dash marks no native modulation.}
\label{tab:image-editors}
\vspace{-0.5em}
{\fontsize{8}{9.6}\selectfont
\definecolor{EditorFluxFour}{HTML}{286785}
\definecolor{EditorFluxNine}{HTML}{B76B13}
\definecolor{EditorQwen}{HTML}{16836E}
\definecolor{EditorHiDream}{HTML}{825D95}
\definecolor{EditorVAREdit}{HTML}{7B7D24}
\definecolor{EditorVAREditEight}{HTML}{A64770}
\setlength{\tabcolsep}{2pt}
\renewcommand{\arraystretch}{1.12}
\begin{tabular*}{\columnwidth}{@{\extracolsep{\fill}}l c c l l@{}}
\toprule
\textbf{Generator} & \textbf{Size} & \textbf{Type} & \textbf{Modulation} & \textbf{Space}\\
\midrule
\textcolor{EditorFluxFour}{FLUX.2 4B}~\cite{fluxklein} & 4B & Diffusion & shift, scale, gate & Latent\\
\textcolor{EditorFluxNine}{FLUX.2 9B}~\cite{fluxklein9b} & 9B & Diffusion & shift, scale, gate & Latent\\
\textcolor{EditorQwen}{Qwen-Image 2.1}~\cite{qwenimage21release} & 7B & Diffusion & scale, gate & Latent\\
\textcolor{EditorHiDream}{HiDream-O1 Full}~\cite{hidreamo1} & 8B & Diffusion & \multicolumn{1}{c}{{\fontsize{10}{10}\selectfont\textendash}} & Pixels\\
\textcolor{EditorVAREdit}{VAREdit-2B}~\cite{varedit2026} & 2B & AR & shift, scale, gate & Latent\\
\textcolor{EditorVAREditEight}{VAREdit-8B}~\cite{varedit2026} & 8B & AR & shift, scale, gate & Latent\\
\bottomrule
\end{tabular*}}
\vspace{-1em}
\end{table}

The proof of concept modifies intermediate features rather than weights, but fits offline on large datasets. We now apply this principle at test time with a few paired demonstrations.

\noindent\textbf{A small control space.}
As Table~\ref{tab:poc} shows, transforming image features
across layers brings them closer to target distributions. In many modern generators, adaptive normalization
provides a native control channel that shifts, scales, and gates image features at each block~\cite{dit}, letting the same model weights
support different generation behaviors. Our probe directly adjusts these per-channel controls: block $b$'s modulation vector $\mathbf a_b$ becomes $\mathbf a_b+\boldsymbol\sigma_b\odot\mathbf M_b$, where only $\mathbf M_b$ is tuned and $\boldsymbol\sigma_b$ is a fixed per-channel scale from the demonstrations. This probe accounts for fewer than $0.005\%$ of the FLUX.2 4B transformer's parameters. For generators without native modulation, the probe inserts equivalent identity-initialized shifts, scales, and gates into each block. Once learnt, it is shared across examples and timesteps;
pretrained weights and instruction context remain fixed.

\noindent\textbf{Supervision from demonstrations.}
Paired visual demonstrations provide natural supervision at test
time~\cite{tttfewshot,varc} for fitting the lightweight probe (\cref{fig:method}).
Starting from identity, we backpropagate through the probe parameters for a few hundred update steps in the model's standard image-editing pipeline, using its own training loss to reproduce each example's target image from its input. After fitting, task-specific predictions are
made through that path on the query image, with the same language instruction and no demonstrations needed at inference.
A single fit can therefore serve every query that shares the task, as in later experimental sections and in the supplementary material.

Combining this compact control space with a few paired demonstrations gives a simple probe that works across diverse generator architectures without modifying their pretrained weights. Rather than learning a new task from scratch, it steers the generator's existing representations toward the demonstrated task and output format, letting us directly measure what pretrained generators can already solve (\cref{sec:poc,sec:ablations}). Full proof-of-concept details, training settings, prompt-token comparisons, and output-encoding tests appear in Supplementary Secs.~C--F.

\section{Experiments on Well-Defined Vision Tasks}
\label{sec:experiments}
\begin{figure*}[t]
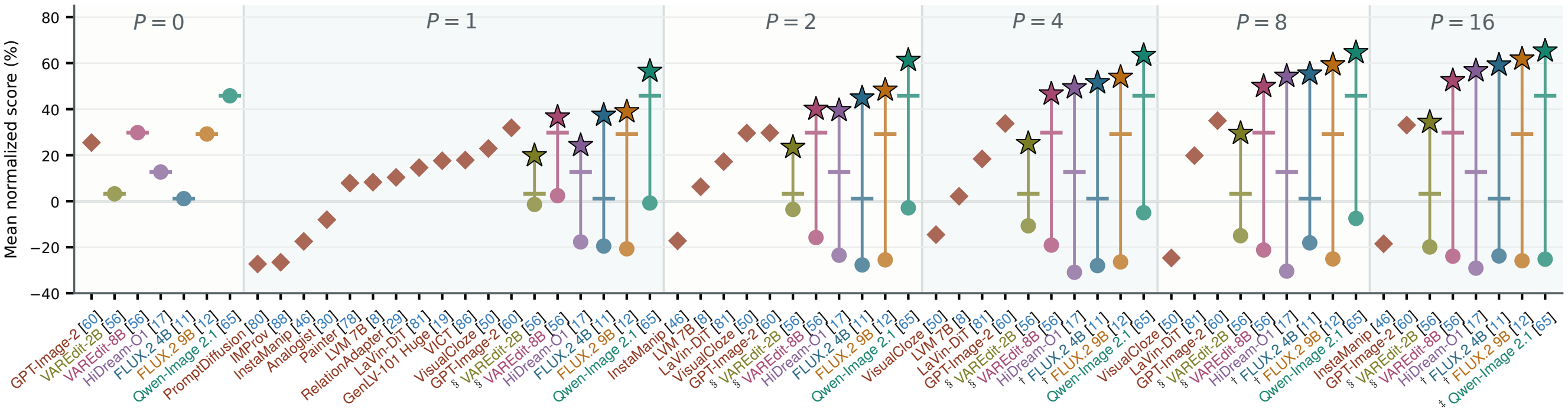

\centering
\resizebox{\textwidth}{!}{\input{figures/validation_summary_horizontal_graphic}}
\vspace{-2em}
\caption[Results on the Generalist Vision Bench validation split.]{\textbf{Results on the Generalist Vision Bench validation split.} $\blacklozenge$ denotes baseline methods, $\bullet$
denotes the image generators' native outputs, and $\bigstar$ denotes the same generators with
our method applied.
Dashes mark each generator's instruction-only ($P=0$) score; vertical lines connect its native and probed scores at each $P$.
Each query uses a fresh fit (and, for $P<16$, a fresh demonstration draw) with a single seed.
\input{figures/validation_summary_horizontal_notes}}
\label{fig:validation-summary}
\vspace{-1em}
\end{figure*}

\begin{figure*}[t]
\centering
\includegraphics[width=\textwidth]{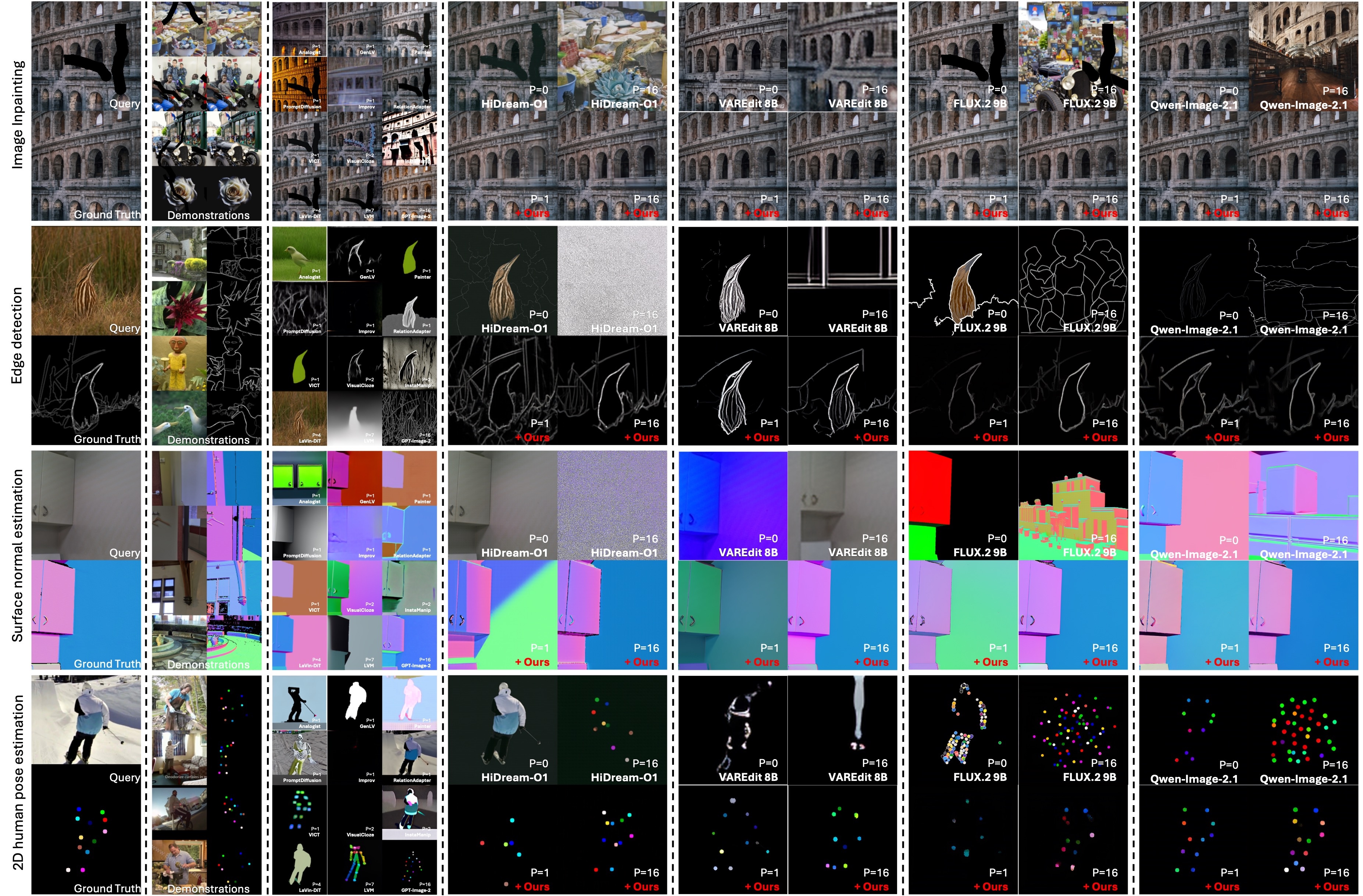}
\vspace{-2em}
\caption{\textbf{Qualitative results.} We show one example from one task in each of the four task families in Generalist Vision Bench.
For baseline methods, we show the best outputs at their recommended $P$. For each generator, the top row shows native editing with the instruction alone ($P=0$) and with sixteen demonstrations in context; the bottom row shows our probe fitted to $P=1$ and $P=16$ pairs. Native editing often keeps the input's appearance or produces collages and noise, even with demonstrations in context. A single fitted pair sets the task's output format, and sixteen bring outputs much closer to the ground truth. Model names and image labels are printed in the insets.}
\label{fig:qualitative}
\vspace{-1em}
\end{figure*}

\subsection{Benchmarking}
\label{sec:benchmark}

\noindent\textbf{Generalist Vision Bench.}
We now test whether probing with a few demonstrations extends
beyond the proof-of-concept tasks to a broad set of well-established computer vision tasks.
Following insights from Taskonomy~\cite{Zamir_2018_CVPR}, we organize
thirteen established vision tasks into four families (Table~\ref{tab:datasets}). Each task
draws on at least two public datasets. Validation samples seventeen
data pairs from one source per task, giving 221 queries in total.
Test uses selected evaluation partitions from two sources per task,
yielding 17,511 queries in total. To isolate model capabilities across tasks, we
apply simple preprocessing to all benchmark images, encoding ground truth in a common RGB image interface and resizing or cropping regions of interest to $256\times256$.

\noindent\textbf{Base generators and baselines.}
We study six instruction-guided pretrained image generators of diverse architectures, sizes, and families
(Table~\ref{tab:image-editors}), with released weights unmodified. Besides general-purpose generators, we compare with
multi-purpose visual prompting methods: GenLV~\cite{genlv},
PromptDiffusion~\cite{promptdiffusion}, RelationAdapter~\cite{relationadapter},
VisualCloze~\cite{visualcloze}, LaVin-DiT~\cite{lavindit},
InstaManip~\cite{instamanip}, IMProv~\cite{improv}, and Analogist~\cite{analogist};
generalist models: LVM~\cite{lvm} and
Painter~\cite{painter}; the test-time training counterpart VICT~\cite{vict};
and the state-of-the-art GPT-Image-2~\cite{gptimage2}.

\noindent\textbf{Metrics.}
\label{sec:ablation-score}
Simple task-specific postprocessors convert RGB outputs into the formats each metric requires.
We use standard metrics, such as $\delta_1$ for depth, mIoU and PQ for segmentation, PCK and NME for keypoints, and perceptual error (LPIPS) for restoration. For each task, we normalize a score $s$ to $100\,(s-s_{\mathrm{copy}})/(s_{\mathrm{GT}}-s_{\mathrm{copy}})$, so that a naive copy baseline (returning the query input unchanged)
maps to $0\%$ and the scored ground truth to $100\%$. Scores are not clipped, so they can drop below copy. Because ground truth is also encoded and decoded through RGB images, any conversion error is already built into the $100\%$ reference. Averaging equally across all thirteen tasks gives the mean normalized score $G$, representing progress toward ground truth.

\noindent\textbf{Setup.}
We evaluate $P\in\{1,2,4,8,16\}$ demonstration pairs, plus instruction-only
native editing at $P=0$. For each query,
we fit a fresh probe (without seeing the query) to demonstrations randomly selected from the query's data source (for validation, from the task's other 16 images). For $P\geq1$, native
generators receive the same demonstrations and task description through paired input--output layouts tailored to their native interfaces;
at $P=0$, they receive only the query and a fixed language instruction using their default editing paths. We compare multiple language prompts and inference settings on the validation split and fix tuned settings for testing. Benchmark results rely on a single seed, but each query uses $P$ freshly sampled demonstration pairs. All details are presented in Supplementary Secs.~B--C. Beyond Generalist Vision Bench, we conduct extensive experiments on official benchmarks in Supplementary Sec.~A, strictly following those benchmarks' official protocols, including drawing demonstrations from the training split and using exact scoring as required.

\noindent\textbf{Quantitative results.}
\label{sec:results}
\Cref{fig:validation-summary} shows mean normalized scores $G$ across thirteen tasks on the validation split; numerical results are in Supplementary Sec.~B. Our simple probing improves
aggregate performance over native editing across all tested generators and demonstration counts. \emph{Over all tasks and all generators, the average score $G$ rises from $20\%$ ($P=0$) to $55\%$ ($P=16$).}
The median score rises from $25\%$ to $66\%$, and family gains range from 29 points for semantic prediction to 52 for geometry. HiDream-O1, without native modulation, rises from $12.7\%$ to $56.7\%$, so the effect needs no native modulation pathway.
Fitting to a single pair ($P=1$) lifts the mean to $36\%$ and beats the validation-selected instruction-only baseline for every generator, and at
$P=16$ the four diffusion generators lead every baseline method, even at its best $P$, by over $20$ points (the strongest, GPT-Image-2, reaches $35.0\%$ at $P=8$). Moreover, we observe that simply passing examples as extra input images instead hurts native editing at every $P\geq1$; for Qwen-Image 2.1, $G$ drops from $45.8\%$ to $-25.2\%$ at $P=16$.
For FLUX.2 9B~\cite{fluxklein9b}, probing raises depth $\delta_1$ from $0.485$ to $0.965$ and reduces denoising LPIPS from $0.532$ to $0.184$ over instruction-only editing.
We find that Qwen-Image 2.1 is strong on saliency and inpainting at $P=0$, consistent with its reported foreground extraction and mask-guided editing~\cite{qwenimage21release}, but weak on segmentation, where our probing raises semantic mIoU from $0.285$ to $0.496$ and instance PQ from $0.070$ to $0.382$ at $P=16$.
\emph{On the test split, the six generators' mean $G$ rises from $23\%$ ($P=0$) to $57\%$ ($P=16$)}; the best test baseline is VisualCloze at $27.8\%$, and the test-time training counterpart VICT obtains only $16.9\%$. Beyond our benchmark, with the same probing at $P=256$, frozen Qwen-Image 2.1 under official protocols reaches $72.1\%$ 19-class mIoU on Cityscapes (vs.\ $69.9\%$ for Vision Banana~\cite{visionbanana}) and $0.088$ AbsRel ($\delta_1=0.942$) on unaligned NYUv2 metric depth. On external benchmarks, we find that a single probe fitted on one dataset can be easily transferred to different datasets with unseen cameras and sensors: this frozen NYUv2 probe transfers zero-shot to iBims-1 ($0.180$ AbsRel vs.\ $0.540$ native and $0.401$ spatial prior) and SUN RGB-D ($0.184$ Xtion, $0.125$ Kinect v2).

\noindent\textbf{Qualitative results.}
\Cref{fig:qualitative} shows qualitative outputs for one task per family.
A probe fitted to a single demonstration pair already captures most of the tasks' formats (e.g., styles of edge maps, normal-map colors, or joint dots), and more pairs bring all of the models' outputs much closer to ground truth. More visuals are presented in Supplementary Sec.~K.
\begingroup
\raggedbottom
\subsection{Ablation Studies}
\label{sec:ablations}

Unless otherwise noted, ablations use FLUX.2 4B~\cite{fluxklein} with $P=16$ on the validation split. These comparisons use a matched
400-update reference run with a mean normalized score of $59.2\%$ ($1.1\%$ for native editing at $P=0$). Every ablation averages three seeds on the same demonstrations; Supplementary Secs.~D and~I provide further ablations.

\noindent\textbf{Role of demonstrations.} First, we replace each task's language instruction with either an empty prompt or a prompt from an irrelevant task. Without a correct task
instruction, fitting the probe only on image tokens still achieves scores of $57.0\%$ and $57.3\%$, respectively; even the strongest model, Qwen-Image 2.1, drops by only one point without task instructions ($63.9\%$ vs.\ $64.9\%$). \emph{The demonstrations thus carry the task specification, and an explicit instruction is not essential.}
Next, we randomly misalign demonstration answers with their inputs and fit the probe on these mismatched demonstrations. Performance drops to $-50.8\%$. This proves that the probe elicits the underlying task rather than memorizing any given paired patterns. Using demonstrations from other datasets for the same task gives $54.6\%$, retaining $92\%$ of the original score, even though their images, annotations, and conventions can differ. \emph{This proves that probing elicits consistent task behavior that transfers across sources.}

\noindent\textbf{Ablation on modulation components.}
Extending \cref{sec:poc} to Generalist Vision Bench, we fit each of the three modulation components separately: shifts, scales, and gates. They score $56.2\%$, $57.3\%$, and
$54.7\%$, respectively, compared with $59.2\%$ for their combination.
\emph{This shows that scales alone, with only one-third of the probe parameters, retain $97\%$ of the performance.}
\begin{figure}[t]
\centering
\includegraphics[width=\columnwidth]{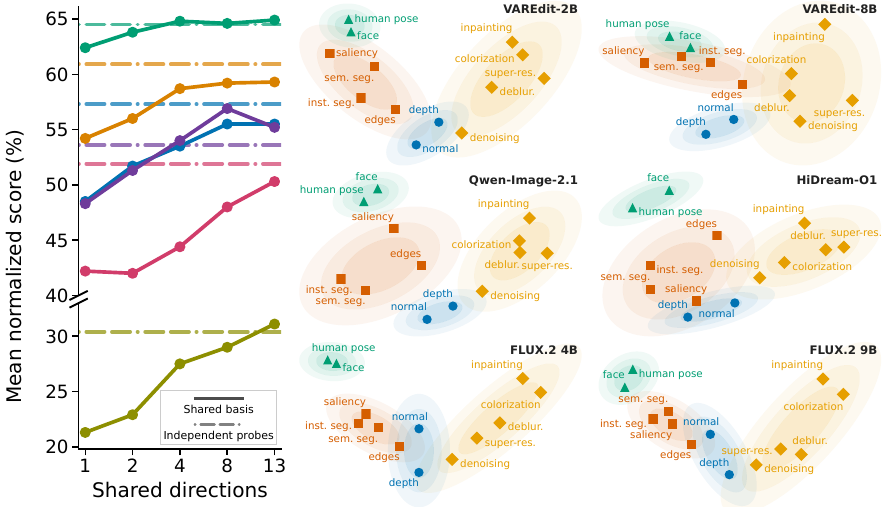}
\vspace{-2.25em}
\caption{\textbf{Task structure in pretrained generators.}
Left: mean normalized scores when task probes combine $r$ shared adjustment patterns (shared basis) versus independent probes; colors follow
the generators in \cref{tab:image-editors} and \cref{fig:validation-summary}.
Right: two-dimensional similarity maps of task directions for each generator. Colors and shading follow the four predefined task families.}
\label{fig:model-analysis}
\vspace{-1em}
\end{figure}

\begin{figure}[t]
\centering
\includegraphics[width=\columnwidth]{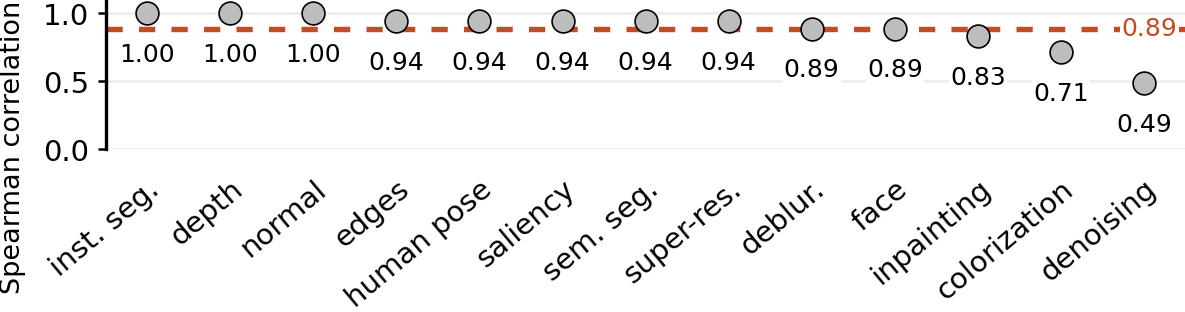}
\vspace{-2em}
\caption{\textbf{Probe predicts training outcomes.}
Spearman correlation of all six generator rankings between our light
probe and heavy LoRA tuning. The dashed line marks the mean correlation.}
\label{fig:probe-forecast}
\vspace{-1em}
\end{figure}

\noindent\textbf{Does weight tuning make better task specialists?}
Weight-tuning methods, such as LoRA~\cite{lora}, may also raise task performance, but they change the pretrained model weights, so their gains are harder to attribute to model pretraining. With rank-256 LoRA adapters, the tuned model reaches $59.0\%$ under the same number of updates, but with 1,280 times as many fitted parameters (236M); reducing to rank-3 adapters requires only 2.76M parameters (still 15 times as many as ours), but only reaches $58.5\%$.
One important constraint for test-time training methods is their fitting efficiency. Even when we give $4\times$ more updates to both rank-256 LoRA tuning and our probing, the LoRA-tuned model still yields similar performance ($59.3\%$ vs.\ $58.7\%$). It is also interesting to note that with a larger training budget, our probing becomes less effective.
Following \cref{sec:poc}, we further test our probe and weight tuning on randomly shuffled transformer weights across all thirteen tasks. At 400 updates, both rank-256 LoRA ($-39.3\%$) and our probe ($-39.4\%$) fall below copy. But with $4\times$ more updates, only LoRA tuning rises above copy ($9.1\%$), while our probe drops to $-45.0\%$. We present more evidence on the reliance on pretrained model weights in Supplementary Sec.~D.

\subsection{Analyzing Pretrained Generators}
\label{sec:model-analysis}

Because all six generators are probed with the same compact parameterization, the fitted probes can serve as an instrument to study the generators themselves. For all experiments in this section, we report results averaged over three seeds; Supplementary Sec.~I gives full tables, prompt-free controls, held-out task tests, and per-task details.

\noindent\textbf{Diverse tasks share a few common probe patterns.}
Here we fit all thirteen tasks jointly on a fixed
set of $P=8$ pairs per task: instead of fitting independent probes
$\mathbf m\in\mathbb R^{d}$ per task (all $\mathbf M_b$ stacked), we write each task's probe as a weighted mix of $r$ shared directions,
$\mathbf m=\mathbf U\mathbf a$, using a shared basis $\mathbf U\in\mathbb R^{d\times r}$ and just $r$ numbers $\mathbf a\in\mathbb R^{r}$ per task. The remaining nine
validation images of each task serve as held-out queries.
In \cref{fig:model-analysis} (left), even one direction with one coefficient per task reaches 70--97\% of the independent fits' scores across generators, and with eight directions every generator is within four points of its independent reference. Recovery broadly tracks generator strength: with one direction, Qwen-Image 2.1, the strongest, reaches $97\%$ ($62.4\%$ vs.\ $64.5\%$), and VAREdit-2B, the weakest, $70\%$ ($21.3\%$ vs.\ $30.4\%$). \emph{It is interesting to observe that thirteen diverse vision tasks thus share a few probe directions, and stronger generators need fewer per-task coefficients.} We also find that the language instruction plays an important role at small $r$: the instruction stays fixed during the mixed fitting; removing it drops rank~1 scores sharply ($63.3\%\to48.0\%$ on Qwen-Image 2.1), yet rank~4 still recovers nearly the full score without text ($61.9\%$ vs.\ $63.9\%$).

\noindent\textbf{Probe directions group tasks by family.}
At full rank, $r=13$, each generator decides for itself whether tasks share directions.
Embedding the cosine similarities between task directions (after subtracting the average probe across all thirteen tasks) in two dimensions with multidimensional scaling (\cref{fig:model-analysis}, right) places tasks
of the same family mostly close together, with face landmarks and human pose a close pair in all six generators. Throughout the whole process, models are not aware of the predefined task family labels, yet this grouping pattern emerges in diffusion and autoregressive generators alike. Scaling FLUX.2 from 4B to 9B preserves its task layout (Spearman $0.985$ between task-pair similarities), while different model families arrange tasks differently. \emph{Probing thus reveals a task structure in each generator that metric scores do not show.}

\noindent\textbf{Light probing predicts heavy training outcomes.}
Which generator handles a task best is usually found by training each on it~\cite{visionbanana}. Within each task, we rank
the six generators by scores after our lightweight probing on $P=16$ demonstration pairs and heavy rank-256 LoRA~\cite{lora} tuning on $P=1{,}024$ pairs with an $8\times$ training budget. The two rankings agree at a mean Spearman correlation of $0.89$ (\cref{fig:probe-forecast}), versus $0.64$ for simply ranking models by their fine-tuned scores on the other tasks. The probe also predicts which generator excels on a specific task: after removing generator and task averages, it correlates with LoRA-tuned scores at Pearson $0.67$ ($p\le0.0002$, permutation test), versus $0.17$ for instruction-only editing. \emph{The probe thus forecasts on which tasks a generator will perform well under heavy task-specific fine-tuning}.

\section{Experiments on Extended Tasks}
\label{sec:extended-tasks}

We next examine whether the probe can steer pretrained image generators toward tasks beyond well-established benchmarks. Supplementary Secs.~A, G, and~H provide full details and many more evaluations. Unless otherwise
noted, we use Qwen-Image 2.1 throughout this section, given its leading performance on Generalist Vision Bench.

\subsection{Composition of Tasks}
\label{sec:composition}
\begin{figure}[t]
\centering
\includegraphics[width=\columnwidth]{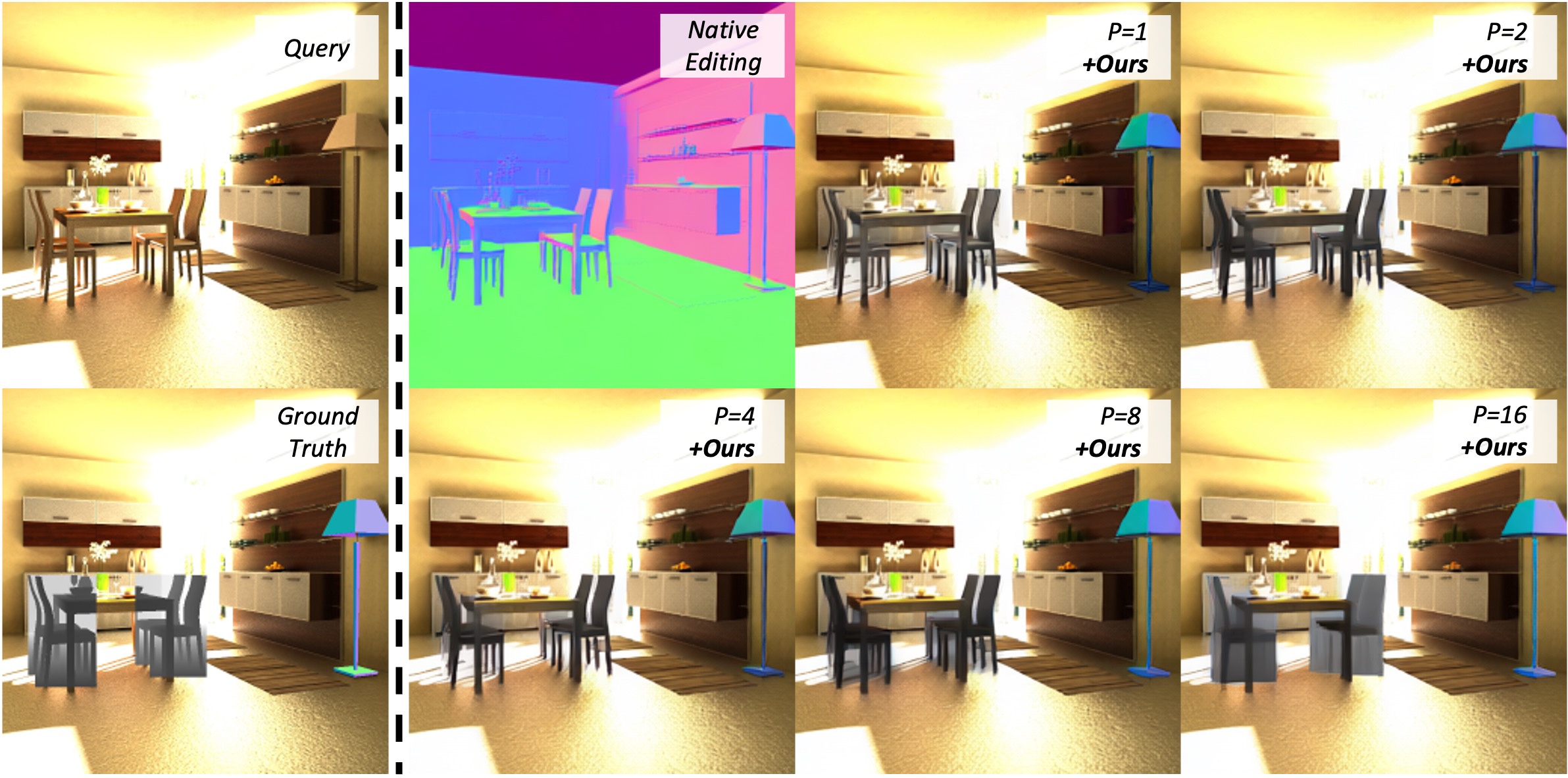}
\vspace{-2em}
\caption{\textbf{Composing tasks.} Four different tasks are combined in this example; here, with more demonstrations, our method steers the generator closer to the ground truth.}
\label{fig:composition}
\vspace{-1em}
\end{figure}

A direct extension of our benchmark is to combine several tasks in one output, which the generator is unlikely to have seen during pretraining. We combine object localization, binary segmentation, depth estimation, and surface normal estimation on Hypersim~\cite{hypersim}.

The generator must render depth inside every chair's rectangular bounding box and 3D surface-normal colors on every lamp's silhouette, with normals taking precedence at overlaps. All other pixels,
$84.3\%$ on average, must remain unchanged. Boxes and masks are not
provided as inputs; the generator must infer the regions and output
conventions from a fixed instruction and the demonstrations.

\Cref{fig:composition} illustrates one example. All demonstration pairs use images distinct from the queries.
Native editing converts the entire photograph into a normal map.
Over 34 queries, \emph{the simple probe steers the pretrained model to preserve the photograph and render the composed regions as instructed}: at $P=16$, average L1 pixel error on pixels
that should stay unchanged falls from $107.5$ to $6.8$, and whole-image
perceptual error (LPIPS) falls from $0.735$ to $0.184$. Inside target regions, probing cuts L1 error below copy in chair boxes ($101.0\to84.1$) and lamp masks ($84.1\to58.7$), raises mask IoU ($0.15\to0.33$), edges chair depth $\delta_1$ ($0.52\to0.57$), and lowers lamp normal error ($91.5^\circ\to60.7^\circ$).

\subsection{Spatial Reasoning Tasks}
\label{sec:spatial-reasoning}
\begin{figure}[t]
\centering
\includegraphics[width=\columnwidth]{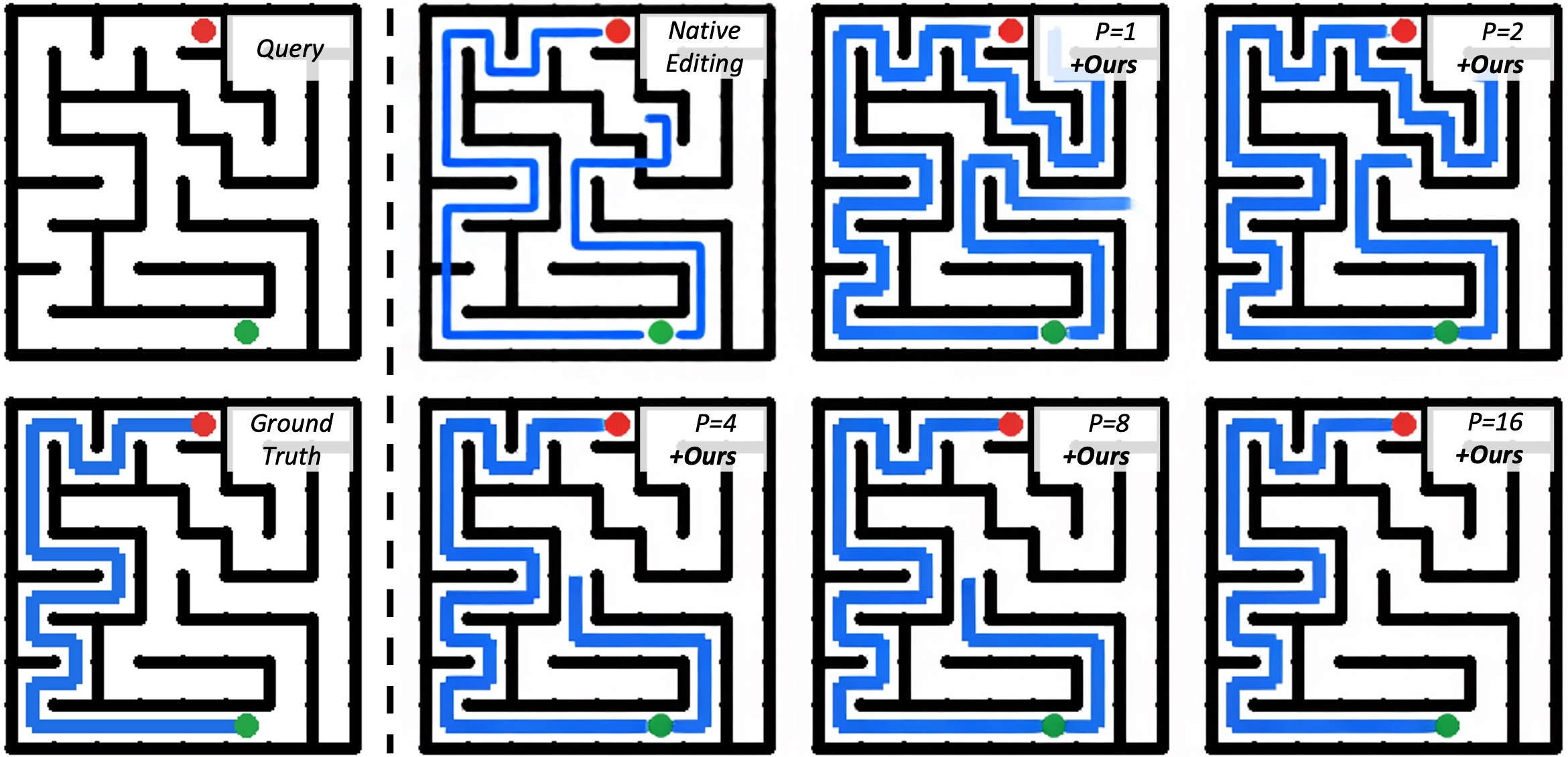}
\vspace{-2em}
\caption{\textbf{Maze solving.} Pretrained image generators can be steered toward spatial reasoning tasks. Using 16 demonstration pairs of solutions
to the same maze with different endpoints, our method produces the correct solution for 9 of 32 mazes; one is shown.}
\label{fig:maze}
\vspace{-1em}
\end{figure}

We further consider a more challenging task: maze-path drawing, which requires both understanding the maze's structure and precise pixel generation. The generator receives a maze with marked start and end
points and is instructed to draw a single blue route through the open
corridors.

We generate $8\times8$ mazes at $256\times256$ using the VisRO maze generator from AdaLoop~\cite{adaloop2026}. The demonstration and query mazes share the same layout and wall style; only their endpoints are explicitly controlled to be distinct.
Figure~\ref{fig:maze} shows results for one held-out query maze.
At $P=1$, the probe begins to steer the generator toward the task's basic rule (no wall crossing) and output convention (correct color and width of the solution path). With more demonstration pairs, overlap between predicted and true corridor steps (route-edge IoU) rises from $0.42$ to $0.68$. \emph{At $P=16$, the simple probe fitted separately for each query solves 9 of 32 held-out queries}, whereas native editing, scrambled answers, and copying the closest-endpoint route all solve none.

We further challenge the generator with cross-maze generalization: demonstrations are $8\times8$ mazes and queries are 32 unseen $12\times12$ mazes in varied appearances and layouts. Native editing unsurprisingly solves none. \emph{Fitted only on simple mazes, the simple probe transfers to complex ones}: with one fit of 6,400 updates on $P=1{,}024$ demonstrations, the model obtains strict success (an exact match to the solution) on 23 of 32 ($71.9\%$) queries. This success is replicated at $68.1\%$ across four fresh sets of mazes and 128 unseen layouts ($697/1{,}024$), while shuffling the transformer weights drops probe performance to $0\%$ at the same update budget.

\FloatBarrier
\section{Conclusion}
\label{sec:discussion}
\label{sec:conclusion}

Our central message is simple: pretrained image generators already provide a strong foundation for generalist vision, while text instructions alone fail to bring out their true potential. With all pretrained weights frozen, fitting a tiny modulation-like probe to reshape layer features from a few visual demonstrations lifts six diverse generators from 20\% to 55\% on validation and from 23\% to 57\% on a large-scale test set of 17,511 queries. A simple probe also reveals shared internal task structure, forecasts heavy fine-tuning rankings, and extends to official benchmarks and more challenging tasks that the model has hardly seen during pretraining.
While simple and effective, our proposed probing method requires access to model internals with standard backpropagation updates, which leaves room for future efforts on better probing techniques for black-box generators. We hope this research brings meaningful perspectives for researchers in pretraining, generalist modeling, computer vision, model interpretation, and beyond.

\section*{Acknowledgments}
The authors thank Kaiming He for his generous support of compute and resources, as well as valuable advising at an early stage of the project during Tiange Xiang's visit. The authors also thank Keshigeyan Chandrasegaran for feedback on the manuscript. This work was partially funded by Stanford HAI, a Stanford HAI graduate fellowship, and UST.

\FloatBarrier
\clearpage
\endgroup
{
    \small
    \bibliographystyle{ieeenat_fullname}
    \bibliography{benchmark}
}
\end{document}